\documentclass{article}

\usepackage{arxiv}

\usepackage[utf8]{inputenc}
\usepackage[T1]{fontenc}
\usepackage[english]{babel}
\usepackage{graphicx}
\usepackage{amsmath,amssymb,amsthm}
\usepackage{booktabs}
\usepackage{tabularx}
\usepackage{adjustbox}
\usepackage{xcolor}
\usepackage{microtype}
\usepackage[numbers,sort&compress]{natbib}
\usepackage{url}
\usepackage[colorlinks=true,allcolors=blue!60!black]{hyperref}
\usepackage{doi}

\newcommand{\swf}{SW-F1}
\newtheorem{proposition}{Proposition}

\makeatletter
\renewcommand{\paragraph}[1]{\@startsection{paragraph}{4}{\z@}{1.5ex \@plus 0.5ex \@minus 0.2ex}{-1em}{\normalsize\bfseries}{#1.}}
\makeatother
\renewcommand{\shorttitle}{Similarity Weighted F1}
\renewcommand{\headeright}{}
\renewcommand{\undertitle}{}

\title{Similarity Weighted F1: How Similarity between Objects Affects Model Evaluation}

\author{
  Fazlourrahman Balouchzahi \\
  Instituto de Investigaciones en\\ Matem\'aticas Aplicadas y Sistemas \\
  Universidad Nacional\\ Aut\'onoma de M\'exico \\
  Mexico City, Mexico \\
  \texttt{fbalouc@iimas.unam.mx}
  \And
  Grigori Sidorov\thanks{Corresponding author.} \\
  Centro de Investigaci\'on\\ en Computaci\'on \\
  Instituto Polit\'ecnico Nacional \\
  Mexico City, Mexico \\
  \texttt{sidorov@cic.ipn.mx}
  \AND
  Ildar Batyrshin \\
  Centro de Investigaci\'on\\ en Computaci\'on \\
  Instituto Polit\'ecnico Nacional \\
  Mexico City, Mexico \\
  \texttt{batyr1@cic.ipn.mx}
  \And
  Alexander Gelbukh \\
  Centro de Investigaci\'on\\ en Computaci\'on \\
  Instituto Polit\'ecnico Nacional \\
  Mexico City, Mexico \\
  \texttt{gelbukh@cic.ipn.mx}
}

\date{}

\hypersetup{
  pdftitle={Similarity Weighted F1: How Similarity between Objects Affects Model Evaluation},
  pdfauthor={Fazlourrahman Balouchzahi, Grigori Sidorov, Ildar Batyrshin, Alexander Gelbukh},
  pdfkeywords={Evaluation metric, F1 score, SW-F1, near-duplicate, train--test overlap, similarity weighting},
}

\begin{document}

\maketitle

\begin{abstract}
F1 score counts every test item as an independent case. Many test sets contain near-copies or items from the training data, and these repeated items inflate the score. Padding a test set with copies of items that one model answers correctly also moves that model up the ranking. Exact deduplication removes identical copies only, and near-duplicate filters need a similarity threshold. Similarity Weighted F1 (\swf) gives each test item a weight that decreases with the number of similar items in the test set. An item and its near-copies thus share a single vote, and the score reports the effective number of independent cases behind it. \swf{} was evaluated in 26 experiments on synthetic, tabular and image data, with expected outcomes recorded in advance. Under padding, it removed 53--78\% of the favored model's ranking gain on ten tabular test sets and about three quarters on CIFAR-10. On test sets without repeated items, its rankings remained close to those of the traditional measures. On six test sets that partly repeat their training data, accuracy differed from accuracy on new cases by 2.5--10 points. The weighting removed 14--78\% of this gap on five of the six sets. Two extensions were less successful: credit for hard items failed on independent data, and under distribution shift the score helped only for tabular covariate shift. \swf{} is recommended next to F1 whenever a test set may contain repeated, overlapping or padded items. In practice, we recommend to report both F1 and \swf{}.
\end{abstract}


\section{Introduction}
\label{sec:intro}

Similarity between objects is the basic idea behind all machine learning methods. A nearest neighbor or kernel classifier, for example, assigns a new object to the class whose objects it resembles most. Similarity can inform model evaluation in the same way. Classification models are compared, ranked and selected on the basis of their performance on a held-out test set, most often measured by F1 score or accuracy (closely related measures). Both measures count every test item once, whatever its similarity to the other items, and thus implicitly treat the test set as a sample of independent cases.

In practice, test items are rarely independent. Many test sets contain copies or near-copies of other test items or of items from the training data. Near-duplicates link the training and test images of CIFAR \cite{barz2020cifair}, most records of KDD Cup 99 are exact duplicates \cite{tavallaee2009detailed}, overlap between training and test data affects over 4\% of the validation sets of standard language-modeling corpora \cite{lee2022deduplicating}, and duplicated code inflates the reported metrics of models of code by up to 100\% \cite{allamanis2019adverse}. Test sets may also be assembled from overlapping sources, and data augmentation or repeated measurement can produce items that differ only slightly.

Such redundancy distorts evaluation in three ways. Each occurrence of a repeated item is counted as a separate case, so the influence of a case on the score grows with the number of its copies. Test items that also occur in the training data raise the score above the level that a model attains on new cases. Finally, a test set padded with copies of items that one model answers correctly moves that model up the ranking. The problem addressed in this work is how to evaluate models on such test sets so that each distinct case is counted once.

Exact deduplication removes identical copies once identity has been defined, and near-duplicate filters remove items above a similarity threshold (Section~\ref{sec:related}). Both make a keep-or-remove decision for each item, and the score computed afterward retains no record of the number of independent cases behind it.

An evaluation score for such test sets should satisfy three requirements: near-copies should share a single vote without a threshold or a definition of identity, the score should report the number of independent cases on which it rests, and comparisons on test sets of distinct items should remain unchanged, so that the score can be reported alongside F1. Reweighting by class or group satisfies the first requirement only for annotated blocks of items \cite{brodersen2010balanced,sagawa2020distributionally}. None of these approaches satisfies all three requirements.

Similarity Weighted F1 (\swf) is proposed in this work to meet these requirements. It assigns each test item a weight inversely proportional to its summed similarity to the test set, so that an item and its near-copies share a single vote.

Any similarity measure suited to the data can be used. This work uses a Gaussian kernel of the distance between items, which for embeddings is a function of their cosine similarity (Section~\ref{sec:width}). It also reports the effective test size implied by the weights and includes accuracy, balanced accuracy and group-averaged accuracy as special cases. Since the weights depend only on the test inputs and a kernel width, the score requires neither a deduplication decision nor annotation, and every item is retained with a graded weight.

When should \swf{} be used? Reported alongside F1, it indicates whether a result rests on distinct cases or on repeated ones. It suits the comparison of methods. F1 remains the estimate of performance in use when the test set is a faithful sample of the cases met in practice.

Two related questions are also considered. The first concerns hard items, that is, items close to the decision boundary, which resemble items of another class as much as items of their own: a model that answers hard items correctly should rank above one that answers only easy items, which suggests crediting correct answers on hard items and penalizing errors on easy ones. Section~\ref{sec:hard} shows that this idea reduces to an importance weight under which hard items count~more.

The second concerns distribution shift: at a wide kernel width, common kinds of input receive less weight, so a score computed on the familiar test set may anticipate a covariate shift under which rare kinds become common.

The aim of this work is to define \swf{} and to examine its behavior through four research questions:
\begin{itemize}
  \item[RQ1] Does SW-F1 stop copies added to a test set from changing the ranking of models?
  \item[RQ2] How does SW-F1 change model evaluation on test sets without added copies, such as those with natural duplicates or training overlap?
  \item[RQ3] Can SW-F1 give more weight to correct answers on hard items without rewarding label noise or favoring one class?
  \item[RQ4] Does SW-F1 on a familiar test set predict the performance of models under distribution shift better than accuracy does?
\end{itemize}

The main contributions of this research are as follows:
\begin{enumerate}
  \item \swf, its special cases and properties, including a one-vote cap for exact copies and an effective test size (Section~\ref{sec:method}).
  \item Evidence that added copies are largely neutralized on tabular and image data when the kernel width matches the scale of near-copies, with rankings on test sets of distinct items left in place, and a comparison of similarities and widths (Section~\ref{sec:res-copies}).
  \item Evidence that the weighting corrects the level of the score on test sets that partly repeat their training data, where it removes 14--78\% of the distance between accuracy and accuracy on new cases on five of six sets (Section~\ref{sec:res-clean}).
  \item An analysis of credit and penalty for hard items, which reduces them to an importance weight, and a test of a kernel-based importance that passed on the data used to design it and failed on independent data, together with the cause of the failure (Section~\ref{sec:res-hard}).
  \item A characterization of the score under distribution shift, with modest information for tabular covariate shift and none for other shifts (Section~\ref{sec:res-shift}).
  \item The research log, code, per-seed results and model-level scores of every experiment.
\end{enumerate}

In practice, we recommend reporting both F1 and \swf{}. Note that traditional F1 answers the question: "In this dataset, what is the performance of my method?" (practical performance). While \swf{} answers the question "Given this dataset and a metric of similarity for smoothing influence of similar objects, what is performance of my method?" (theoretical performance). Thus, F1 gives practical answer, while SW-F1 is more fair for general comparison of methods.

\section{Related Work}
\label{sec:related}

Repeated items in evaluation data are usually removed before a score is computed. The duplicate records of KDD Cup 99 led to its deduplicated successor NSL-KDD \cite{tavallaee2009detailed}, and near-duplicate removal from training corpora reduces memorization and train--test overlap in language models \cite{lee2022deduplicating}. Near-duplicate filters compare MinHash signatures of text \cite{lee2022deduplicating} or embeddings of images and text \cite{abbas2023semdedup,barz2020cifair} and remove items above a similarity threshold. 

Such filters act on the data before evaluation and decide for each item whether it stays. \swf{} acts inside the score, keeps every item with a graded weight and reports the effective number of cases. The same principle has been applied one level higher: when results are aggregated over many benchmarks, weighting by the density of benchmark descriptions keeps repeated or closely related benchmarks from gaining influence \cite{lin2026balance}. \swf{} applies it to the items within one test set.

Counting near-identical elements about once has a precedent in text comparison. Soft cardinality counts the elements of a set by their similarity to each other, so that near-identical elements together count about once \cite{jimenez2010soft}. With unit element weights and the softness parameter $p=1$, the total \swf{} weight of a test set is its soft cardinality, and \swf{} applies this counting to true positives, false positives and false negatives with similarities taken over the whole test set. 

The soft cosine measure \cite{sidorov2014soft} supplies similarities between texts that share no words and is a candidate kernel for text data. Similarity also enters precision and recall in a different role. Soft precision and recall credit a prediction by its similarity to the gold item \cite{franti2023soft}, and fuzzy precision and recall evaluate systems against soft gold labels \cite{harju2023fuzzy}. These measures compare a prediction with its target. \swf{} compares the test inputs with each other, so the two ideas address different questions and can be combined.

Reweighting the items of a test set is itself established for classes and groups. Balanced accuracy gives each class the same total weight \cite{brodersen2010balanced}, and worst-group accuracy reports the weakest of several annotated groups \cite{sagawa2020distributionally}. Balanced accuracy and the mean of the group accuracies arise from \swf{} with block kernels (Proposition~\ref{prop:special}). A smooth kernel needs no class or group annotation, and Section~\ref{sec:res-shift} tests whether it recovers annotated groups.

Item weights can also express how hard an item is. Instance hardness and its neighborhood measure kDN, the share of an item's nearest neighbors with another label, describe how hard an item is to classify, and the share of a pool of models that misclassify an item serves as an empirical hardness \cite{smith2014instance}.

Instance-oriented performance measures give test instances different importance \cite{yu2021credibility}, and item response theory estimates item difficulty from the responses of many models \cite{lalor2016irt,rodriguez2021evaluation}. The hardness used in RQ3 is a class-size-corrected kernel version of kDN, computed before any model is scored, and model-pool hardness serves as its independent check.

A weighted score on the familiar test set may also carry information about performance under distribution shift, the question of RQ4. Accuracy on held-out data from the familiar distribution is strongly correlated with accuracy under many natural shifts \cite{recht2019imagenet,miller2021accuracy}, which limits the room for any score computed on familiar data.

Label-free estimators predict shifted performance from unlabeled target data \cite{garg2022leveraging}, and importance weighting corrects for covariate shift with the density ratio between target and source \cite{shimodaira2000improving}. \swf{} uses neither target data nor a density~ratio. 

Shifts in tabular data have been described as changes of the inputs or of the relation between inputs and labels, with the latter dominant in common benchmarks \cite{liu2023need}, and benchmarks of tabular and in-the-wild shifts supply the domains used in RQ4 \cite{gardner2023tableshift,ding2021retiring,koh2021wilds}.

\section{Similarity Weighted F1}
\label{sec:method}

The idea of \swf{} is to give each test item a share of a vote that shrinks with the number of its look-alikes in the test set. An item without look-alikes then counts fully, and a group of near-copies counts about as much as a single item. Formally, let a test set contain items $x_1,\dots,x_n$ with labels $y_i$ and predictions $\hat y_i$ of a model. 

Similarity $k(x_i,x_j)\in[0,1]$ with $k(x,x)=1$ is fixed in advance and computed from the inputs alone, so that it is the same for every model under comparison. The weight of item $i$ is
\begin{equation}
  w_i = \frac{1}{\sum_{j=1}^{n} k(x_i,x_j)} .
  \label{eq:weight}
\end{equation}
The denominator counts the look-alikes of item $i$, the item itself included. An item without look-alikes therefore keeps a weight close to one. 

An item with three exact copies and no other look-alikes has a denominator of four and a weight of one quarter, so the four identical items together hold the weight of one item. The weights replace the unit counts of the confusion matrix. For a positive class, the weighted counts are $\mathrm{TP}_w=\sum_{i:\,y_i=1,\hat y_i=1} w_i$, $\mathrm{FP}_w=\sum_{i:\,y_i=0,\hat y_i=1} w_i$ and $\mathrm{FN}_w=\sum_{i:\,y_i=1,\hat y_i=0} w_i$, and the weighted precision, recall and F1 are
\begin{equation}
\begin{split}
  \text{SW-P}&=\frac{\mathrm{TP}_w}{\mathrm{TP}_w+\mathrm{FP}_w},\qquad
  \text{SW-R}=\frac{\mathrm{TP}_w}{\mathrm{TP}_w+\mathrm{FN}_w},\\
  \text{\swf}&=\frac{2\,\text{SW-P}\,\text{SW-R}}{\text{SW-P}+\text{SW-R}} .
\end{split}
\end{equation}
SW-accuracy, the weighted share of correct answers, is $\sum_i w_i[\hat y_i=y_i]/\sum_i w_i$, where $[\cdot]$ is one if the condition holds and zero otherwise. A score with no positive predictions is set to zero.

\begin{figure}[htb!]
  \centering
  \includegraphics[width=\linewidth]{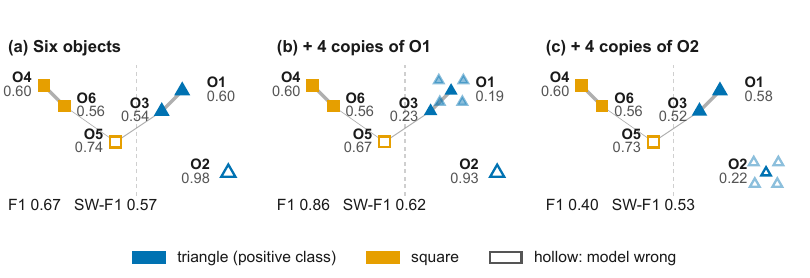}
  \caption{Weights (numbers) and scores on six objects of two classes, alone and with four near-copies added}
  \label{fig:shapes}
\end{figure}

Figure~\ref{fig:shapes} shows the weights on six objects of two classes, printed next to each object. The look-alike pairs O1--O3 and O4--O6 share their votes and receive weights between 0.54 and 0.60. 

The isolated objects O2 and O5 keep weights of 0.98 and 0.74.

When four near-copies of the correctly answered O1 are added, F1 rises from 0.67 to 0.86. \swf{} rises only from 0.57 to 0.62, since O1 and its four copies together hold a weight of 1.06, about one~vote. 

Four near-copies of the missed O2 lower F1 to 0.40 and \swf{} only to 0.53.

\subsection{Special Cases}
Three familiar scores are special cases of the weighting. Each arises from a block kernel, which treats all items of a block as copies of each other.

\begin{proposition}\label{prop:special}
With $k(x_i,x_j)=[i=j]$, \swf{} equals F1 and SW-accuracy equals accuracy. With $k(x_i,x_j)=[y_i=y_j]$, SW-accuracy equals balanced accuracy. With $k(x_i,x_j)=[g_i=g_j]$ for group labels $g$, SW-accuracy equals the mean of the group accuracies.
\end{proposition}
\begin{proof}
With a block kernel every item of a block $B$ of size $|B|$ receives $w_i=1/|B|$, so each block contributes total weight one and its accuracy enters with equal weight. Single items, classes and groups are the three choices of blocks.
\end{proof}

In each case, every block counts as one vote. 

A smooth kernel forms such groups from the data itself, with no annotation of classes or groups.

\subsection{Properties}

Two properties protect the score against copies.

\begin{proposition}[one-vote cap]\label{prop:cap}
An item together with any number $c$ of exact copies holds total weight at most one.
\end{proposition}
\begin{proof}
Each of the $c+1$ identical items has a row total of at least $c+1$ and a weight of at most $1/(c+1)$.
\end{proof}
\begin{proposition}[duplicating the test set]\label{prop:dup}
For a fixed kernel, repeating the whole test set $m$ times leaves SW-precision, SW-recall, \swf{} and SW-accuracy unchanged.
\end{proposition}
\begin{proof}
Every denominator in \eqref{eq:weight} is multiplied by $m$, every weight is divided by $m$, and every count is multiplied by $m\cdot\frac{1}{m}=1$.
\end{proof}

All scores lie in $[0,1]$. The width $\sigma$ of a Gaussian kernel sets how close two items must be to share a vote. With a very small width, only identical items are similar, so on a test set of distinct items every weight is one and the scores equal the standard ones. With a very large width, every item is similar to every other item, all weights become equal, and the scores again equal the standard ones. 

The weighting therefore acts at intermediate widths, where near-copies are similar to each other and unrelated items remain dissimilar.

The effective test size $N_{\mathrm{eff}}=(\sum_i w_i)^2/\sum_i w_i^2$, the effective sample size of Kish \cite{kish1965survey}, expresses the spread of the weights as a number of equally weighted items, and $N_{\mathrm{eff}}/n$ gives it as a share of the test size. For example, 50 copies of a single item added to a test set of 100 distinct items raise the test size to 150 and leave $N_{\mathrm{eff}}$ close to 100. $N_{\mathrm{eff}}$ reflects unequal weights only, so a test set in which every item is copied equally often keeps $N_{\mathrm{eff}}=n$.

The total weight $\sum_i w_i$, the soft cardinality of the test set (Section~\ref{sec:related}), counts the distinct cases in both examples. Propositions~\ref{prop:special}--\ref{prop:dup} were also checked numerically (E0 in Table~\ref{tab:experiments}).

\subsection{Choice of Similarity and Width}
\label{sec:width}
The similarity is a Gaussian kernel of the distance between two items, $k(x_i,x_j)=\exp\!\bigl(-d(x_i,x_j)^2/2\sigma^2\bigr)$. It equals one for identical items and falls toward zero as the distance grows. The width $\sigma$ is a fixed fraction of the median pairwise distance in the test set, so that it adapts to the scale of each data set.

For numeric data, $d$ is the Euclidean distance on standardized features. For mixed numeric and categorical data, $d$ is the Gower distance \cite{gower1971general}. For images, $d$ is the Euclidean distance between unit-normalized embeddings of a frozen encoder outside the evaluated pool, with DINOv2 \cite{oquab2024dinov2} as the primary and CLIP \cite{radford2021learning} as the secondary encoder. For unit vectors $d^2=2(1-s_{ij})$, where $s_{ij}$ is the cosine similarity, so the kernel equals $\exp\!\bigl(-(1-s_{ij})/\sigma^2\bigr)$, the form of an attention softmax with temperature $\sigma^2$.

The width decides what counts as one case. A narrow width merges only near-copies, and a wider width also merges items of the same kind, that is, items from one dense region of the input space. For the purpose of the score, the width is set at the scale of near-copies: $0.02\times$ the median distance for tabular features and $0.2\times$ for embeddings. This setting is called the copy width below, and SW-accuracy and \swf{} use it unless another width is stated.

The tabular copy width was chosen in an exploratory analysis of a two-dimensional toy world, and the embedding width in a diagnostic on CIFAR-10 embeddings, both before the experiments that test them. The wider tabular width of $0.4\times$ the median merges items by kind. It was used in the first copy experiments and in the shift experiments of RQ4, and it changes rankings on clean test sets far more (Section~\ref{sec:res-clean}).

Two further rules were rejected by the experiments. A width of $1\times$ the median distance is too wide to resist copies. A local width, set by the distance to the seventh nearest neighbor \cite{zelnik2004self}, shrinks wherever items crowd together and so cancels the correction.

\subsection{Class-Aware Variant}
\label{sec:lambda}
The basic weight counts look-alikes from every class. A class-aware variant controls how much look-alikes from the other classes count. The row total of item $i$, the denominator of \eqref{eq:weight}, is split into its similarity to the item's own class, $S^+_i=\sum_{j\neq i} k(x_i,x_j)[y_j=y_i]$, and its similarity to the other classes, $S^-_i=\sum_{j} k(x_i,x_j)[y_j\neq y_i]$, which gives the variant
\begin{equation}
  w_i = \frac{1}{1+S^+_i+\lambda\,S^-_i}, \qquad \lambda\in[0,1].
  \label{eq:lambda}
\end{equation}
With $\lambda=1$ it equals \eqref{eq:weight}. Lowering $\lambda$ raises the weight of items surrounded by the other class. With $\lambda=0$, only items of the same class count as look-alikes. This class-aware score moves from accuracy at a tiny width to balanced accuracy at a huge width. It is a soft, model-free counterpart of the neighborhood measure kDN \cite{smith2014instance}. The variant enters RQ1, RQ2 and RQ4 with $\lambda\in\{0, 0.5, 1\}$.

\subsection{Credit for Hard Items}
\label{sec:hard}
Hard items raise a second question. A model that answers hard items correctly may deserve more credit than a model of equal accuracy that answers only easy items. Two preferences express this idea: correct answers on hard items should earn more, and misses on easy items should cost more. Both can be written as a credit and a penalty. Let a model earn a credit $a_i\geq 0$ for a correct answer on item $i$ and pay a penalty $b_i\geq 0$ for a miss, and let $r_i\in\{0,1\}$ mark its correct answers.
\begin{proposition}[credit and penalty]\label{prop:credit}
The difference between the totals $\sum_i \big(r_i a_i-(1-r_i)\,b_i\big)$ of two models depends on the credits and penalties only through $a_i+b_i$.
\end{proposition}
\begin{proof}
$\sum_i \big(r_i a_i-(1-r_i)\,b_i\big)=\sum_i r_i(a_i+b_i)-\sum_i b_i$, and the last term is the same for every model.
\end{proof}
At first sight the two preferences conflict. For two models of equal accuracy, one wrong on the easy items and one wrong on the hard items, the credit favors the model wrong on the easy items, and the penalty favors the other model. Proposition~\ref{prop:credit} resolves the conflict: only the sum $v_i=a_i+b_i$ enters the comparison.

Any split of $v_i$ into credit and penalty shifts the zero point of the score and leaves every comparison of models unchanged. For example, a credit of 2 with no penalty ranks models exactly as a credit of 1 with a penalty of 1. The penalty therefore has no effect of its own on rankings, and what remains is an importance $v_i$ that is larger for hard items. Models are then ranked as by SW-accuracy with weights $v_i$. For reporting, a credit $v_i h_i$ and a penalty $v_i(1-h_i)$ for an item of hardness $h_i\in[0,1]$ give a natural split.

The extension SW-H estimates hardness from the inputs with a second, wider kernel $k^h$ of width $0.4\times$ the median distance. An item counts as hard when it lies close to items of another class. For each class $\ell$, the class density at item $i$~is $D_\ell(i)=\sum_{j:\,y_j=\ell}k^h(x_i,x_j)/n_\ell$, with the item included in its own class. Dividing by the class size $n_\ell$ keeps the smaller class from looking hard.

The hardness is $h_i=D^*(i)/\big(D_{y_i}(i)+D^*(i)\big)$, where $D^*$ is the largest density among the other classes. For two classes, $h_i$ is the kernel posterior of the other class with equal priors. 

The importance $q_i=2\min(h_i,1-h_i)$ is zero deep inside the item's own class and one at the class boundary. It falls again for items that resemble the other class more than their own, since such items are often mislabeled. The weight is
\begin{equation}
  v_i = w_i\,(1+\beta q_i), \qquad \beta=2,
  \label{eq:swh}
\end{equation}
with $w_i$ from \eqref{eq:weight} at the copy width. The narrow kernel merges near-copies, and the wider kernel measures hardness. An item at the class boundary thus counts up to three times as much as an item of the same copy weight deep inside its class.

\section{Experimental Setup}
\label{sec:setup}

\paragraph{Data} The tabular test sets for RQ1--RQ3 fall into three groups. The six design sets were used while the method and its settings were developed: breast cancer (Wisconsin diagnostic) \cite{wolberg1995breast}, heart disease \cite{janosi1989heart}, diabetes \cite{smith1988using}, spambase \cite{hopkins1999spambase}, phoneme and MAGIC \cite{bock2004magic}, the last four obtained from OpenML \cite{vanschoren2014openml}. 

Four further OpenML sets were held back for independent tests: qsar-biodeg \cite{mansouri2013qsar}, kc1, ozone-level-8hr \cite{zhang2008ozone} and blood-transfusion \cite{yeh2009rfm}.

Four more OpenML sets with many duplicate rows, kc2, breast-w (Wisconsin original) \cite{wolberg1990multisurface}, jm1 and mc1, were selected by their share of duplicate rows alone. They test the effect of overlap with the training data first observed on kc1 (Section~\ref{sec:res-clean}). 

In every set, the positive class is the minority class. Three small multi-class sets, Iris \cite{fisher1936use}, Wine \cite{aeberhard1992wine} and $8\times8$ handwritten digits \cite{alpaydin1998optical}, serve the comparison of similarities. Table~\ref{tab:experiments} lists the image data, the sets with natural redundancy and the shifted domains.

\begin{table}[htb!]
\centering
\caption{Experiments in the order of the research questions, with the expected outcomes met}
\label{tab:experiments}
\fontsize{9}{11}\selectfont\setlength{\tabcolsep}{3pt}%
\begin{tabularx}{\linewidth}{@{}ll>{\hsize=.65\hsize\raggedright\arraybackslash}X>{\hsize=1.3\hsize\raggedright\arraybackslash}X>{\hsize=1.05\hsize\raggedright\arraybackslash}X>{\raggedright\arraybackslash}p{2cm}@{}}
\toprule
RQ & ID & Experiment & Data & Comparisons & Met \\
\midrule
-- & E0 & properties & toy data & special cases, cap, duplication & 18 of 18 \\
1 & E2 & near-copies, tabular & six design sets & widths $0.4$, $1\times$, local; accuracy & 3 of 4; 1 in part \\
1 & E2b & near-copies, class-aware & six design sets & $\lambda\in\{0,0.5,1\}$ & 3 of 3 \\
1 & C0 & copy width & design sets; qsar, kc1, ozone, blood & width $0.02$ against $0.4$ & 4 of 4 \\
1 & E2c & near-copies, images & CIFAR-10 test, flipped and shifted copies & DINOv2, CLIP; widths $0.2$, $0.4$ & 3 of 4 \\
1 & IC, IC2 & cosine similarity & Iris; Wine, digits & four cosine forms; Euclidean & 3 of 4; 4 of 6, 1 in part \\
2 & E5 & natural redundancy & KDD Cup 99 \cite{tavallaee2009detailed}; hospital visits \cite{strack2014impact} & one vote per record or patient & 0 of 2; premise 1 of 2 \\
2 & N1 & natural duplicates & kc1, blood; qsar, ozone as controls & deduplication; accuracy on new cases & 0 of 3; premise 1 of 2 \\
2 & N2 & overlap with training data & kc2, breast-w, jm1, mc1 & deduplication; accuracy on new cases & 2 of 4 \\
3 & H0, H1 & hardness weight (toy) & 2-D and 8-D Gaussian worlds & one kernel; two kernels & 5 of 6; 5 of 5 \\
3 & H2, H3 & two kernels, design data & design sets; CIFAR-10; Waterbirds & accuracy; constructed and close pairs & 5 of 9; 2 of 3 \\
3 & H4 & importance function & design data & five candidates & selection rule \\
3 & H5a, H5b & independent test & qsar, kc1, ozone, blood; CelebA \cite{liu2015celeba} & accuracy; model-pool hardness & 2 of 6; 1 of 5 \\
4 & Pilot & pilot & breast cancer \cite{wolberg1995breast}; heart disease, 4 sites & typical vs rough tumors; sites & 1 of 3 \\
4 & E1 & synthetic worlds & 2-D, 8-D mixtures, 4 kinds per class & covariate, class-mix, label shift & 3 of 6; 2 in part \\
4 & E3a & states & ACS income \cite{ding2021retiring}, California $\to$ 11 states & accuracy & 0 of 4 \\
4 & E3b & attribute shifts & ACS coverage, employment; readmission; BRFSS \cite{gardner2023tableshift} & accuracy & 2 of 3 \\
4 & E3c, E3d & class information & 15 shifted sets & balanced accuracy; $\lambda=0$ & 2 of 3; 1 of 4 \\
4 & E3e & images & CIFAR-10 $\to$ 10.1 \cite{recht2019imagenet}, 10.2 \cite{lu2020harder} & encoders, widths, $\lambda$ & 1 of 2 \\
4 & E3f & the variant $\lambda$ & 30 shifted sets & $\lambda\in\{0,0.5,1\}$ & descriptive \\
4 & E3g & spurious correlation & Waterbirds \cite{sagawa2020distributionally}; CelebA & worst-group accuracy & 0 of 3 \\
\bottomrule
\end{tabularx}
\end{table}

\paragraph{Models} For tabular data, a pool of 32--48 classifiers is trained on each split. The pool covers logistic regression at several regularization strengths, nearest neighbors, decision trees, random forests, gradient boosting, support vector machines, naive Bayes, linear and quadratic discriminant analysis and small multilayer perceptrons. 

Weak models, such as logistic regression on a single feature and three models trained on 200 points only, widen the range of model quality. The three small sets use 18 classifiers of the same families.

For images, the pools hold 33--34 models: pretrained CIFAR-10 networks, linear probes on frozen ImageNet backbones at several training sizes, fine-tuned networks at several epochs, and weak models on pixels or color histograms, including a classifier that sees only the image border.

\paragraph{Experiments and comparisons} Table~\ref{tab:experiments} lists the 26 experiments by research question, with their data and the comparisons made. Every weighted score is compared with its unweighted counterpart: SW-accuracy with accuracy, and \swf{} with F1. Further comparisons concern five choices:
\begin{itemize}
  \item the similarity: Euclidean and Gower distances, cosine in four forms, and DINOv2 and CLIP embeddings;
  \item the width: $0.02$, $0.2$, $0.4$ and $1\times$ the median distance, and a local nearest-neighbor width;
  \item the class-aware variant, with $\lambda\in\{0,0.5,1\}$;
  \item the importance function for hard items, with five candidates;
  \item reference scores: exact deduplication, one vote per patient, balanced accuracy and worst-group accuracy.
\end{itemize}
The last column of Table~\ref{tab:experiments} counts the expected outcomes that were met. An outcome met in part held on some of its data sets. A premise is a condition on the data that the expected outcomes assumed, counted over data sets. 

A selection rule is a choice made by a rule fixed in advance, and a descriptive experiment had no expected outcome.

\paragraph{Outcome measures} The experiments use the following measures, grouped by research question.
\begin{itemize}
  \item \emph{Places climbed} (RQ1): the number of ranks that a target model gains when copies of its correctly answered items are added to the test~set.
  \item \emph{Kendall's $\tau$} (RQ1, RQ2): the agreement between two rankings of the same models, equal to one for identical orders. 
  
  RQ1 compares the rankings on the clean and the padded test, and RQ2 compares each score's ranking with the ranking under one vote per distinct case.
  \item \emph{Class ratio} (RQ1, RQ3): the share of weight on the positive class divided by its share of items. A value of one means that the weighting favors neither class.
  \item \emph{Distance from accuracy on new cases} (RQ2): new cases are fresh items whose features do not occur in the training data. The distance of a score is its absolute difference from accuracy on new cases, averaged over the models of the pool. The share of the distance of accuracy that a weighted score removes is reported. Exact deduplication within the test, one vote per distinct feature vector, serves as reference.
  \item \emph{Ranking on new cases} (RQ2): the Spearman correlation between a score and accuracy on new cases, minus the same correlation for accuracy.
  \item \emph{Model-pool hardness} (RQ3): the share of the other models in the pool that miss an item \cite{smith2014instance}. It judges hardness independently of the kernel.
  \item \emph{Constructed pairs} (RQ3): two prediction vectors with equal accuracy, one wrong on the 10\% hardest items and one wrong on a random 10\% of the easiest half. A score passes a test set when it prefers the second vector in at least 19 of 20 seeds.
  \item \emph{Close real pairs} (RQ3): model pairs within one point of accuracy. The agreement of a score with the model that is more accurate on the 20\% hardest items is compared with the agreement of accuracy.
  \item \emph{Label-noise ratio} (RQ3): the weight share of items whose labels were flipped at random, divided by their share under the copy weight alone. A value of one means that mislabeled items receive no extra weight.
  \item \emph{Extra signal} (RQ4): the partial Spearman correlation between a score on the familiar test and accuracy on the shifted set, controlling for familiar-test accuracy. It measures how much the score adds to familiar-test accuracy in predicting performance under shift. Reweighting the same test reduces sampling noise, so this quantity is positive even without shift ($+0.12$ in the eight-dimensional synthetic world). The synthetic worlds therefore report it against the level without shift, and the pilot reports it as a raw correlation. All later experiments report it as a gain over the same quantity on a fresh sample of the familiar distribution, paired by seed.
\end{itemize}

\paragraph{Procedure} Before each experiment was run, its data, models, settings, outcome measures and expected outcomes were recorded in a dated log. Analyses added afterward are labeled exploratory, and deviations from the log are stated where the results are reported. Results are means over 20 seeds, with 95\% bootstrap intervals over seeds. The log, the code, the notebooks that produce the image predictions and embeddings, the per-seed results and the model-level scores are released with the paper. The identifiers in Table~\ref{tab:experiments} match the folders of the released materials.

\section{Results}
\label{sec:results}

\subsection{RQ1: Added Copies}
\label{sec:res-copies}
RQ1 asks whether copies added to a test set can still change the ranking of models. Exact copies are covered by Proposition~\ref{prop:cap}, so the experiments test near-copies. Near-copies were added to the ten tabular test sets of up to 1000 items. Each near-copy is a jittered version of an original item, with noise of 0.02 standard deviations per feature.

A 20\% subset of the items was copied once or three times. The subset held the most typical items, a random selection, or the items that one mid-ranked target model answers correctly. The last case is called targeted padding, since it favors the target model. The copies inherit the predictions of their originals.

\begin{figure}[htb!]
  \centering
  \includegraphics[width=\linewidth]{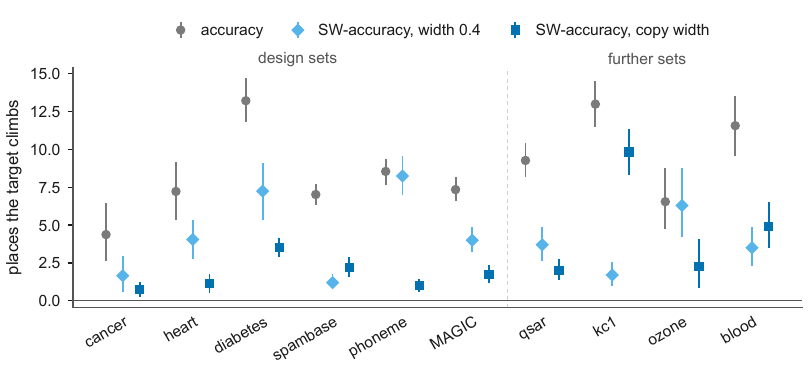}
  \caption{Places a target model climbs when three near-copies of its correct items are added, ten tabular test sets}
  \label{fig:copies}
\end{figure}

\begin{figure}[htb!]
  \centering
  \includegraphics[width=\linewidth]{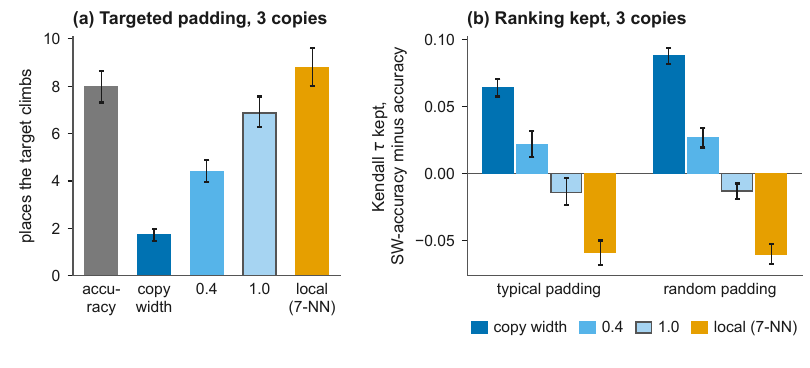}
  \caption{Kernel widths on the six design sets: places climbed under targeted padding (a) and ranking stability (b)}
  \label{fig:widths}
\end{figure}

Under targeted padding with three copies per item, the target model climbs 8.0 places under accuracy on the six design sets. SW-accuracy removes 6.2 of these places (95\% CI [5.6, 6.9]), or 78\%. On the four further sets, the target climbs 10.1 places, and SW-accuracy removes 5.4 ([4.7, 6.0]), or 53\%. Per set, the cut ranges from 3.2 places on kc1 to 9.7 on diabetes (Figure~\ref{fig:copies}). Measured against F1, \swf{} removes 6.1 places on the design sets and 2.9 on the further sets.

The protection depends on the width. On the design sets, SW-accuracy at $0.4\times$ the median removes 3.6 of the 8.0 places, and at $1\times$ the median only 1.1. A local width set by the seventh nearest neighbor lets the target climb 0.8 places further than under accuracy (Figure~\ref{fig:widths}a). The class-aware variants at $0.4\times$ kept the protection and strengthened it slightly as $\lambda$ fell (3.9 places removed at $\lambda=0.5$, E2b).

On the four further sets, the width of $0.4\times$ removes 6.3 of the 10.1 places, 0.95 more than the copy width (CI [0.17, 1.64]). This difference is carried by kc1, where the width of $0.4\times$ removes 11.3 places and the copy width 3.2.

\begin{figure}[tbp]
  \centering
  \includegraphics[width=\linewidth]{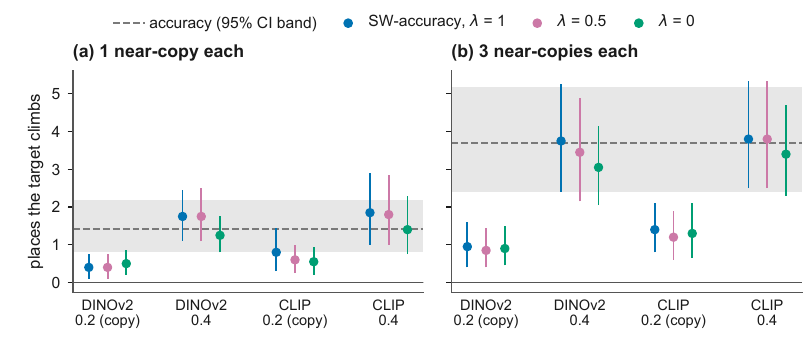}
  \caption{Places a target model climbs when near-copies of CIFAR-10 test images are added}
  \label{fig:imagecopies}
\end{figure}

For images, CIFAR-10 test images were padded with near-copies made by a horizontal flip, a shift of up to two pixels and a small change of brightness. All 34 models predicted on every copy, and they gave the same answer on a copy as on its original 91\% of the time. In DINOv2 space, an image lies closer to its copy (median distance 0.39) than to its nearest other image (0.85), so a copy typically lies closer to its original than any other image does.

Three copies of the items that one model answers correctly lift that model by 3.7 places under accuracy. SW-accuracy at the copy width removes 2.75 of these places (95\% CI [1.75, 3.90]), or 74\% (Figure~\ref{fig:imagecopies}). With CLIP embeddings, the cut is 2.30 places. At $0.4\times$ the median, the cut vanishes ($-0.05$, CI [$-0.53$, $+0.38$]). At this width, the similarity of each image to unrelated images sums to about 100, and three copies add only a few percent to that total.

Padding with typical or random items moves rankings less than targeted padding. Rankings by SW-accuracy also stay more stable under such padding than rankings by accuracy. The gain in Kendall's $\tau$ is $+0.06$ for typical and $+0.09$ for random padding on the tabular sets, and $+0.015$ and $+0.014$ on images, all with intervals above zero (Figure~\ref{fig:widths}b for the design sets). The wider widths give smaller gains in stability, or losses.

At the copy width, the weights stay neutral between the classes: the class ratio is 1.00 to 1.07 on nine of the ten tabular sets. At $0.4\times$ the median, it ranges from 0.39 to 2.87, since the denser class loses weight. On kc1, the class ratio is 1.58 at the copy width. Its natural duplicates are nearly all negatives, so one vote per case raises the share of the positive class.

\begin{table}[tbp]
\centering
\caption{Places a padded model climbs under each similarity, averaged over all 18 targets}
\label{tab:cosine}
\small\setlength{\tabcolsep}{4pt}%
\begin{adjustbox}{max width=\linewidth}
\begin{tabular}{lccccc}
\toprule
Similarity & Iris & Wine & Digits & Class ratio & $\tau$ with macro-F1 \\
\midrule
none (macro-F1) & 1.02 & 1.13 & 1.45 & 1.00 & -- \\
cosine, raw features & 0.99 & 1.12 & 1.44 & 0.94--1.04 & 0.93--0.99 \\
cosine, standardized & 0.93 & 1.15 & 1.44 & 0.82--1.17 & 0.90--0.92 \\
cosine kernel, standardized & 0.68 & 0.26 & 0.25 & 0.64--1.53 & 0.86--0.98 \\
cosine kernel, raw features & 0.66 & 0.76 & 0.28 & 0.53--1.42 & 0.83--0.97 \\
Euclidean, copy width & 0.00 & 0.00 & 0.00 & 0.99--1.01 & 0.96--1.00 \\
\bottomrule
\end{tabular}
\end{adjustbox}
\end{table}

\paragraph{Cosine similarity} Cosine similarity is a common choice for embeddings, so it was compared with the Euclidean kernel at the copy width. The comparison used Iris, Wine and the handwritten digits, with 150, 178 and 1797 items, 4, 13 and 64 features, and 3, 3 and 10 classes.

Four forms of cosine were tested: cosine on the raw and on the standardized features, clipped at zero, and the cosine kernel $\exp\!\bigl(-(1-s_{ij})/\sigma^2\bigr)$ of Section~\ref{sec:width} with $\sigma$ at $0.2\times$ the median on either. Each of the 18 models in turn was made the target, and three exact copies of the items it answers correctly within a random 30\% of the test were added. A first run on Iris with one fixed target, which sat between two distant neighbors in accuracy, prompted this design.

Cosine used directly gives almost no protection (Table~\ref{tab:cosine}), since nearly all items look alike under plain cosine. All features of Iris and Wine are positive, so every pair of items has a cosine of at least 0.81 and 0.97. On the digits, cosine ranges from 0.30 to 0.95, with hundreds of moderately similar neighbors per image. The row totals are therefore large and about equal, the weights are almost uniform, and three copies change them~little.

The cosine kernel removes 81--83\% of the climb on the digits and 33--78\% on the other two sets. It moves the share of weight of a class to between 0.53 and 1.53 times its share of items. 

The Euclidean kernel at the copy width removes the whole climb and leaves the clean ranking in place ($\tau$ 0.96--1.00). These sets contain no near-duplicates and the copies are exact, so this comparison does not probe near-copies.

In short, SW-accuracy removes most of the ranking gain from added near-copies on tabular and image data, provided that the width is set at the scale of near-copies. A wider width protects less on the design sets and on images, and cosine used directly gives almost no protection.

\subsection{RQ2: Test Sets without Added Copies}
\label{sec:res-clean}
RQ2 asks how \swf{} changes model evaluation on test sets without added copies: clean test sets, test sets with natural duplicates, and test sets that overlap their training data.

\paragraph{Clean test sets} On the clean tabular tests, rankings by SW-accuracy agree with accuracy rankings at Kendall $\tau=0.90$ to $1.00$ on all ten sets. The copy width thus leaves comparisons on clean tests nearly unchanged. 

At $0.4\times$ the median, the agreement is only $0.38$ to $0.88$, so the wider width yields a different score. On CIFAR-10, the agreement is $0.996$, and $N_{\mathrm{eff}}/n=0.99$ shows nearly equal weights, as expected for a test set of distinct images.

\begin{table}[tbp]
\centering
\caption{Natural redundancy: agreement with the one-vote-per-case ranking}
\label{tab:natural}
\small\setlength{\tabcolsep}{4pt}%
\begin{adjustbox}{max width=\linewidth}
\begin{tabular}{lcc}
\toprule
 & KDD Cup 99 & Hospital visits \\
\midrule
Reference & one vote per record & one vote per patient \\
Distinct cases in 2000 & 906 & 1408 \\
$\tau$(F1, reference) & 0.995 & 0.944 \\
$\Delta\tau$, \swf{} ($\lambda=0.5$, $0.4\times$ median) & $-0.21$ [$-0.26$, $-0.17$] & $-0.02$ [$-0.03$, $-0.01$] \\
$N_{\mathrm{eff}}/n$: \swf{} / reference & 0.19 / 0.46 & 0.57 / 0.82 \\
\bottomrule
\end{tabular}
\end{adjustbox}
\end{table}

\paragraph{Duplicate records and repeated visits} Two test sets with redundancy that arose without intervention were compared with a reference that gives one vote per distinct case (Table~\ref{tab:natural}). In KDD Cup 99 \cite{tavallaee2009detailed}, 70\% of the 494{,}021 records are exact duplicates. Nearly all of them belong to attack floods that every model answers correctly. A random test of 2000 rows holds about 906 distinct records, so it carries the evidence of about 906 cases. F1 counts all 2000. The F1 ranking stays close to the reference (Kendall $\tau=0.995$), since every model answers the flood records correctly.

\swf{} merges each flood into one case, since flood records are near-identical without being identical. This merging moves the ranking away from the reference, by $\Delta\tau=-0.21$ at $\lambda=0.5$ and $0.4\times$ the median, and by $-0.04$ to $-0.17$ at widths from $0.01\times$ to $0.1\times$ (exploratory). Whether a flood counts as one case or as many is a choice of the evaluator, and \swf{} treats near-identical records as one case.

In the hospital data \cite{strack2014impact}, 46\% of visits belong to patients with several visits. The test holds all visits of randomly drawn patients, the models are trained on other patients, and the reference gives each patient one vote. The F1 ranking agrees with the reference at $\tau=0.944$, and \swf{} moves it by only $-0.02$. The nearest visit of another patient is usually closer than the patient's own other visit (median Gower distance 0.05 against 0.17). The weights are therefore unrelated to patient identity at every width.

\begin{table}[tbp]
\centering
\caption{Ranking of models on new cases: change in rank correlation relative to accuracy}
\label{tab:dups}
\small\setlength{\tabcolsep}{4pt}%
\begin{adjustbox}{max width=\linewidth}
\begin{tabular}{lcccc}
\toprule
 & kc1 & blood & qsar & ozone \\
\midrule
Test items seen in training & 0.47 & 0.35 & 0 & 0 \\
$\tau$(accuracy, deduplicated accuracy) & 0.97 & 0.93 & 1.00 & 1.00 \\
\midrule
SW-accuracy & $-0.02$ & $-0.03$ & $0.00$ & $-0.01$ \\
Exact deduplication & $-0.01$ & $-0.02$ & $0.00$ & $0.00$ \\
SW-H & $-0.10$ & $-0.06$ & $0.00$ & $+0.01$ \\
SW-accuracy, $0.4\times$ median & $-0.16$ & $-0.18$ & $-0.31$ & $-0.03$ \\
\bottomrule
\end{tabular}
\end{adjustbox}
\end{table}

\paragraph{Ranking on new cases} Two of the further OpenML sets contain many exact duplicates. In kc1, 52\% of rows belong to duplicate groups, the largest with 112 rows, and in blood-transfusion 42\%. The rows were split into 50\% for training, 25\% for the test and 25\% fresh rows. With this split, 47\% (kc1) and 35\% (blood) of the test items have their exact feature vector in the training data.

The question recorded in advance was whether a score with one vote per case predicts the ranking of models on new cases better than accuracy (Table~\ref{tab:dups}). On these two sets it does not. SW-accuracy lowers the Spearman correlation with new-case accuracy by 0.02 and 0.03, and exact deduplication within the test by 0.01 and 0.02. SW-H and SW-accuracy at $0.4\times$ the median lower it more.

Deduplication changes the ranking little ($\tau=0.97$ and $0.93$), since nearly every model answers the repeated items correctly. On qsar and ozone, which hold almost no duplicates, SW-accuracy changes the correlation by only $-0.003$ and $-0.011$.

\paragraph{Overlap with the training data} The same overlap shifts the level of every score. Models answer the test items seen in training far more often correctly, 23 points more often on kc1. Accuracy on the test therefore overstates accuracy on new cases.

On kc1, the models average 0.85 on the test and 0.74 on new cases, 10.2 points apart per model. SW-accuracy averages 0.77 and lies 3.0 points from new-case accuracy. It thus removes 70\% of the distance (7.2 points, CI [6.9, 7.5]; exploratory). Exact deduplication within the test removes less and leaves 4.1 points. The effective test size of SW-accuracy, $N_{\mathrm{eff}}/n=0.68$, indicates that the test holds about two thirds as many independent cases as items.

On blood, the seen items are answered 6.3 points more often correctly. The distance per model stays at 2.9 to 3.0 points under all three scores. The reason is that accuracy on the test lies only 1.8 points above new-case accuracy on average. The rest of the distance varies from model to model in both directions.

\begin{table}[tbp]
\centering
\caption{Test sets that overlap their training data: distance of each score from accuracy on new cases, in points}
\label{tab:overlap}
\small\setlength{\tabcolsep}{4pt}%
\begin{adjustbox}{max width=\linewidth}
\begin{tabular}{lcccccc}
\toprule
 & kc1 & blood & kc2 & breast-w & jm1 & mc1 \\
\midrule
Test items seen in training & 0.47 & 0.35 & 0.30 & 0.37 & 0.20 & 0.81 \\
Accuracy on seen minus new test items & 22.7 & 6.3 & 17.5 & 8.9 & 14.8 & 2.9 \\
\midrule
Accuracy & 10.2 & 2.9 & 6.5 & 3.4 & 3.2 & 2.5 \\
Exact deduplication within the test & 4.1 & 2.9 & 4.9 & 3.0 & 1.4 & 1.0 \\
SW-accuracy & 3.0 & 3.0 & 4.5 & 3.0 & 0.7 & 1.0 \\
Share removed by SW-accuracy & 70\% & $-2$\% & 30\% & 14\% & 78\% & 61\% \\
$N_{\mathrm{eff}}/n$, SW-accuracy & 0.68 & 0.84 & 0.81 & 0.83 & 0.86 & 0.38 \\
\bottomrule
\end{tabular}
\end{adjustbox}
\end{table}

The effect was then tested on four further sets, chosen by their share of duplicate rows alone, with the expected outcomes recorded in advance (Table~\ref{tab:overlap}). On every one, accuracy lay 2.5 to 6.5 points from new-case accuracy. SW-accuracy removed 30\% of this distance on kc2, 14\% on breast-w, 78\% on jm1 and 61\% on mc1, all with intervals above zero.

Over all six sets, SW-accuracy came as close to new-case accuracy as exact deduplication, or closer, on five sets, and 0.1 points less close on blood. Its effective test size lay within 0.05 of that of deduplication on all six. On mc1, 81\% of the test items occur in the training data. There, SW-accuracy also predicted the ranking of models on new cases better than accuracy ($\Delta\rho=+0.08$, CI [$+0.02$, $+0.14$]). Its effective test size of 0.38 indicates fewer than two fifths as many independent cases as items.

Two of the four expected outcomes were met. The other two concerned mc1, where models answer seen and new items about equally well. They expected no change in level or ranking there, and both improved.

In short, RQ1 and RQ2 together show two harms of redundancy. Repeated items that models answer differently move the ranking, as under targeted padding. Repeated items that models answer more often correctly than new ones inflate the level of every score. On the overlap sets, accuracy lay up to 10 points from accuracy on new cases. One vote per case reduces both harms, and SW-accuracy achieves this without a definition of identity. The cost is 0.02 to 0.03 in rank correlation on kc1 and blood, and the gain is 0.08 on mc1. On clean test sets, the copy width leaves comparisons nearly unchanged.

\subsection{RQ3: Credit for Hard Items}
\label{sec:res-hard}
RQ3 asks whether \swf{} can give more weight to correct answers on hard items without rewarding label noise or favoring one class. Section~\ref{sec:hard} reduced this goal to an importance weight, and two designs of that weight were tested.

\paragraph{One kernel} The first design used a single kernel. It multiplied the weight \eqref{eq:weight} at $0.4\times$ the median by $1+2h_i$, where $h_i$ is the hardness of item $i$. The test used a two-dimensional world of two overlapping Gaussian classes, with hardness given by the true posterior. A model wrong on 100 random easy items should outscore a model of the same accuracy that is wrong on the 100 hardest items, as Section~\ref{sec:hard} requires. The weighted score ranked the two models in this order in 0 of 20 seeds.

The hard items sit where the two classes meet, which is the densest region. The redundancy weight therefore halved their weight (mean 0.0052 against 0.0101 for the easiest half). In other words, density weighting rewards rare items, and rare items are seldom hard.

\paragraph{Two kernels, design data} The two-kernel weight \eqref{eq:swh} separates the two jobs: the narrow kernel merges copies, and the wide kernel measures hardness. It was first tested in the same toy world and in an eight-dimensional world with four kinds of input per class, which played no part in its design. There it ranked the two models correctly in 20 of 20 seeds. It gave mislabeled items no extra weight, with a label-noise ratio of 1.01, against 1.34 and 1.49 for a linear importance $q_i=h_i$.

On the six design sets and the CIFAR-10 and Waterbirds data, it kept the copy protection of RQ1. It removed 6.3 of 8.0 places on the tabular sets and 2.6 to 2.85 of 3.7 on CIFAR-10. Its class ratio was 1.00 to 1.07, so it favored neither class. It passed the constructed pairs on all six tabular sets and on Waterbirds.

On close real pairs of tabular models, it agreed with the model that is more accurate on hard items more often than accuracy did (+0.034, CI [+0.024, +0.044]). On Waterbirds, it gained $+0.14$ in predicting shifted accuracy and $+0.10$ in predicting worst-group accuracy.

CIFAR-10 failed the constructed pairs with the pooled hardness $1-D_{y_i}/\sum_\ell D_\ell$, which exceeds 0.5 for many hard items when there are ten classes. The hardness of Section~\ref{sec:hard} was then chosen among five importance functions by a rule fixed before the comparison. All these results were obtained on the data used to design the extension.

\begin{figure}[tbp]
  \centering
  \includegraphics[width=\linewidth]{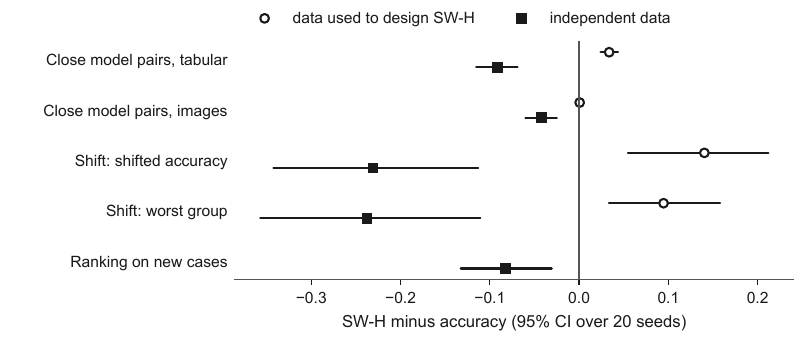}
  \caption{SW-H against accuracy on the data used to design it and on independent data}
  \label{fig:hardness}
\end{figure}

\paragraph{Independent test} The final weight was then tested on the four further OpenML sets and on CelebA \cite{liu2015celeba} (Figure~\ref{fig:hardness}). 

On the OpenML sets, two of six expectations were met: rankings stayed stable under padding, and mislabeled items received no extra weight (label-noise ratio 0.99 to 1.03). The constructed pairs passed in 20, 18, 16 and 14 of 20 seeds (kc1, ozone, qsar and blood), so only kc1 met the criterion of 19.

On close real pairs, SW-H agreed with the model that is more accurate on hard items less often than accuracy did ($-0.092$, CI [$-0.115$, $-0.069$]). This held on the sets without duplicates as well ($-0.07$ on qsar and $-0.04$ on ozone). Its copy cut of 6.2 of 10.1 places equaled that of SW-accuracy at $0.4\times$ the median (6.3). Its class ratio was 1.38 on kc1, for the reason given in Section~\ref{sec:res-copies}. 

On the new cases of kc1 and blood, SW-H lowered the rank correlation by $0.08$, against $0.02$ for SW-accuracy.

CelebA was used with blond hair as the label and sex as the spurious attribute. Blond men make up 1\% of the familiar pool and a quarter of the balanced test. 

One of five expectations was met (class ratio 0.84). SW-H lost $0.23$ (CI [$-0.34$, $-0.11$]) in predicting balanced-test accuracy and $0.24$ in predicting worst-group accuracy. It failed the constructed pairs in all 20 seeds and agreed less often than accuracy on close pairs ($-0.04$).

\paragraph{Why it fails} Kernel hardness and model-pool hardness diverge on new data. In DINOv2 space, the CelebA classes overlap, so the importance is close to its maximum for nearly every image (group means 0.79 to 0.94). It is lowest for blond women, the very items that the models find hard (exploratory). Balanced accuracy, a plain class correction, gains $+0.52$ on the same CelebA measure (exploratory), so most of that shift is a change in the class mix.

The extension gives a hard item more weight only where the kernel sees the item as hard. On the independent data, the kernel did not see what the models found hard. The copy weight, the other half of SW-H, kept its protection in every copy test. In short, hardness estimated from the inputs alone did not transfer to new data, and the extension is not recommended in this form.

\subsection{RQ4: Shift}
\label{sec:res-shift}
RQ4 asks whether \swf{} on a familiar test set predicts the performance of models under distribution shift better than accuracy does. A wide kernel lowers the weight of common kinds of input, so the familiar test is weighted more like a shifted population in which rare kinds become common. The shift experiments therefore used the wider width: $0.4\times$ the median for tabular data and embeddings, and $1\times$ in the first synthetic study (Section~\ref{sec:width}). Each experiment reports the extra signal defined in Section~\ref{sec:setup}.

\begin{figure}[ttb!]
  \centering
  \includegraphics[width=0.9\linewidth]{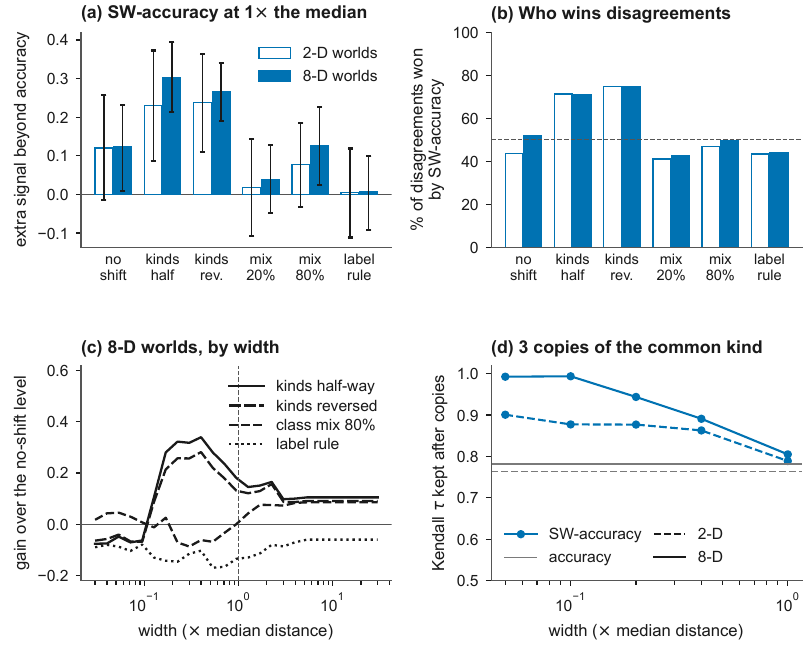}
  \caption{Synthetic worlds: extra signal, disagreements between scores, width and copies}
  \label{fig:synthetic}
\end{figure}

\paragraph{Synthetic worlds} In the synthetic worlds, each class is a mixture of four kinds of inputs, with shares of 70, 15, 10 and 5\% in the familiar data, in two and eight dimensions. Per world, 32 models are trained, and 20 worlds are drawn per dimension. Three kinds of shift are applied. Under covariate shift, the shares of the kinds move toward the reverse order. Under a class-mix shift, the share of class~1 becomes 20\% or 80\%. Under a label-rule shift, the labels of one kind flip.

Covariate shift yields gains of $+0.11$ to $+0.18$ over the no-shift level at $1\times$ the median (Figure~\ref{fig:synthetic}a). An exploratory width scan reached up to $+0.34$ at $0.4\times$ (Figure~\ref{fig:synthetic}c). Under a changed class mix or label rule, the gains lie between $-0.12$ and $0.00$. Weights shuffled across items give $+0.02$ to $+0.07$, which serves as a reference level for gains that arise by chance.

When SW-accuracy and accuracy disagree on which of two models is better, SW-accuracy is right in 71--75\% of the disagreements under covariate shift. Under the other shifts, it is right in 41--52\% (Figure~\ref{fig:synthetic}b). In an exploratory check with three near-copies of the common kind, SW-accuracy kept the ranking at $\tau=0.79$ to $0.99$, depending on the width, against 0.76 to 0.78 for accuracy (Figure~\ref{fig:synthetic}d).

\begin{figure}[tbp]
  \centering
  \includegraphics[width=\linewidth]{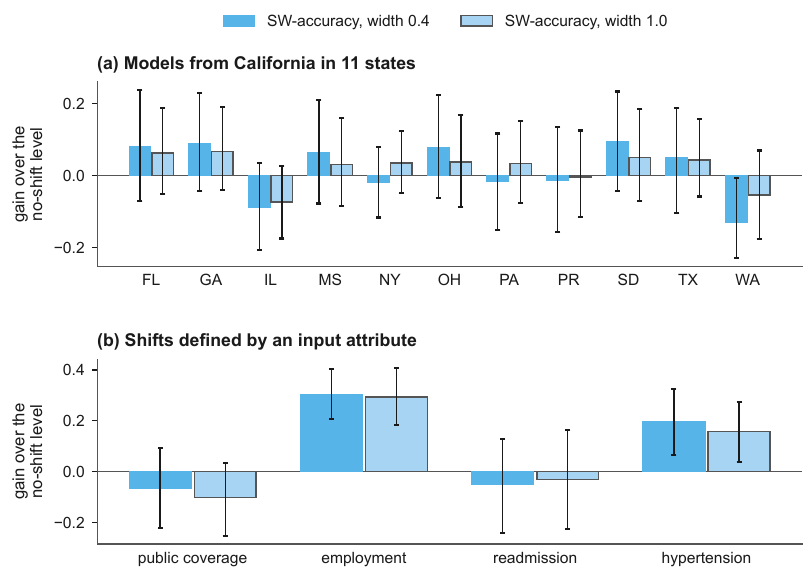}
  \caption{Tabular shift: models from California in 11 states (a) and shifts defined by an input attribute (b)}
  \label{fig:shifttab}
\end{figure}

\paragraph{Tabular data} On the ACS income task \cite{ding2021retiring}, models trained in California were checked in 11 other states. The pooled gain is $+0.02$ (CI [$-0.10$, $+0.14$]; Figure~\ref{fig:shifttab}a), with an interval that includes zero. The states differ from California in the share of high incomes and in the relation between features and label \cite{liu2023need}.

Four further tasks isolate covariate shift by defining the shifted domain through an input attribute \cite{gardner2023tableshift}: public coverage split by disability, employment split by education, hospital readmission split by admission through the emergency room \cite{strack2014impact}, and hypertension split by body-mass category. On these tasks, the pooled gain is $+0.10$ (CI [$+0.04$, $+0.15$]). The gain is carried by employment ($+0.30$) and hypertension ($+0.20$), and public coverage ($-0.07$) and readmission ($-0.05$) show no gain (Figure~\ref{fig:shifttab}b).

A breast-cancer pilot with a shift induced by tumor texture and smoothness \cite{wolberg1995breast} gives a raw extra signal of $+0.23$, measured without a no-shift baseline. Heart-disease data from four hospitals show no consistent gain.

\begin{figure}[htb!]
  \centering
  \includegraphics[width=\linewidth]{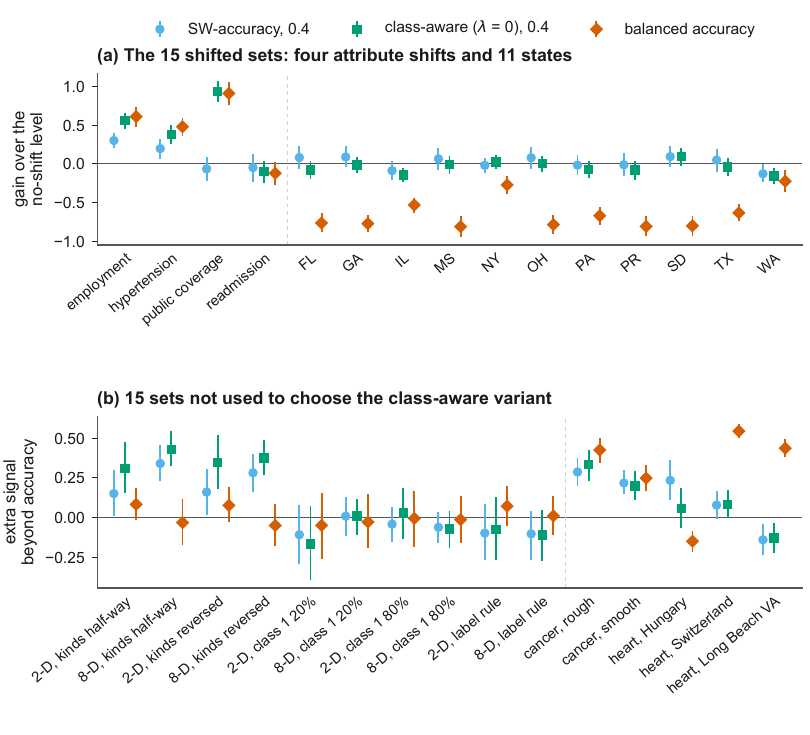}
  \caption{Each score on the 15 shifted sets (a) and on 15 sets not used to choose the class-aware variant (b)}
  \label{fig:classinfo}
\end{figure}

\paragraph{Class information} Several of these shifts also change the class mix, so balanced accuracy \cite{brodersen2010balanced} serves as a reference. It gains strongly where the share of positives moves toward or past 50\%: by $+0.91$ for public coverage (24\% $\to$ 64\% positives), $+0.61$ for employment and $+0.48$ for hypertension (Figure~\ref{fig:classinfo}a). 

It misleads in the states, with gains of $-0.23$ to $-0.81$, where the share of high incomes falls away from 50\%. The sign of its gain thus follows the direction of the change in class mix, which is unknown before deployment.

The class-aware variant with $\lambda=0$ follows balanced accuracy on the attribute shifts and stays near zero across the states (mean $-0.04$, worst $-0.16$). 

On 15 further shifted sets that played no part in choosing it, the result was mixed, and SW-accuracy with $\lambda=1$ remained the primary score (Figure~\ref{fig:classinfo}b). Across 30 shifted sets, no value of $\lambda$ was best (E3f).

\begin{figure}[ttb!]
  \centering
  \includegraphics[width=\linewidth]{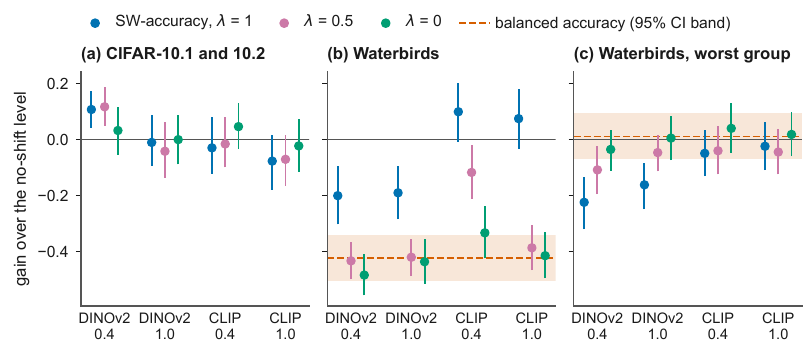}
  \caption{Image shift: CIFAR-10.1 and 10.2 (a), and Waterbirds shifted (b) and worst-group accuracy (c)}
  \label{fig:shiftimg}
\end{figure}

\paragraph{Images} Models trained on CIFAR-10 were checked on CIFAR-10.1 \cite{recht2019imagenet} and CIFAR-10.2 \cite{lu2020harder}. The class-aware variant with $\lambda=0.5$ at $0.4\times$ the median was made the primary score before the predictions were produced. It gains $+0.12$ (CI [$+0.05$, $+0.19$]), and SW-accuracy with $\lambda=1$, the score first recorded, gains $+0.11$. The gain vanishes for CLIP, at $1\times$ the median (Figure~\ref{fig:shiftimg}a) and at the copy width (exploratory). Little room is left for any score here: accuracy on the familiar test already ranks the models at Spearman $\rho=0.95$ and $0.89$ with shifted accuracy \cite{miller2021accuracy}.

On Waterbirds \cite{sagawa2020distributionally}, 33 models were trained on images where 95\% of birds appear on their usual background, and checked on images with balanced backgrounds. The gain is $-0.44$ (CI [$-0.50$, $-0.37$]) on shifted accuracy and $-0.11$ on worst-group accuracy (Figure~\ref{fig:shiftimg}b,c). 

The rare groups receive no extra weight: waterbirds on land and landbirds on water make up 5.0\% of the familiar test and receive 5.1\% of the weight. On CelebA, SW-accuracy at the copy width loses $0.15$ (CI [$-0.27$, $-0.03$]) on the balanced test.

In short, \swf{} adds modest information under covariate shift, in the synthetic worlds and on two of four tabular tasks, where common kinds of input lose weight. It adds nothing when the class mix or the label rule changes, and it loses under spurious correlation, where the rare groups are rare combinations of common features.

\section{Discussion}
\label{sec:discussion}

\subsection{Summary}
Table~\ref{tab:map} collects the outcomes of the four research questions and the mechanism behind each outcome. The main mechanisms are discussed~below.

\begin{table}[htb!]
\centering
\caption{Summary of outcomes}
\label{tab:map}
\footnotesize\setlength{\tabcolsep}{3pt}%
\begin{tabularx}{\linewidth}{@{}>{\hsize=.9\hsize\raggedright\arraybackslash}Xl>{\hsize=1.2\hsize\raggedright\arraybackslash}X>{\hsize=.9\hsize\raggedright\arraybackslash}X@{}}
\toprule
Setting & Section & Effect & Mechanism \\
\midrule
Exact copies & \ref{sec:method} & at most one vote (proof) & copies raise each other's row total \\
Added near-copies, tabular & \ref{sec:res-copies} & places gained by padding cut by 78\% and 53\% & copies raise each other's row total \\
Added near-copies, images & \ref{sec:res-copies} & cut by 74\% at the copy width; none at $0.4\times$ & background similarity hides copies at wide widths \\
Cosine similarity (Iris, Wine, digits) & \ref{sec:res-copies} & none used directly; up to 83\% as a narrow kernel & all items alike under plain cosine \\
Clean test sets & \ref{sec:res-clean} & $\tau$ with accuracy 0.90 to 1.00 & few near-copies \\
Duplicate records (KDD), repeated visits & \ref{sec:res-clean} & F1 close to one vote per case; \swf{} merges floods & floods are near-identical records \\
Overlap with training data (six sets) & \ref{sec:res-clean} & 14--78\% of the distance to new-case accuracy removed on five sets & seen items answered more often correctly \\
Credit for hard items, design data & \ref{sec:res-hard} & $+0.03$ tabular; $+0.14$ Waterbirds & kernel hardness \\
Credit for hard items, new data & \ref{sec:res-hard} & $-0.04$ to $-0.24$ & kernel and model hardness diverge \\
Covariate shift, synthetic and tabular & \ref{sec:res-shift} & $+0.11$ to $+0.18$; $+0.10$ pooled, 2 of 4 tasks & common kinds lose weight \\
Class mix or label rule & \ref{sec:res-shift} & none & the inputs do not change \\
Images, CIFAR-10.1/10.2 & \ref{sec:res-shift} & $+0.12$ for one encoder and width & accuracy already ranks models well \\
Spurious correlation (Waterbirds, CelebA) & \ref{sec:res-shift} & $-0.44$; $-0.15$ & a rare combination is not a rare region \\
Class information (balanced accuracy) & \ref{sec:res-shift} & $+0.91$ to $-0.81$ & sign follows the change in class mix \\
\bottomrule
\end{tabularx}
\end{table}

\subsection{Mechanisms}
\paragraph{Background similarity} The protection against copies depends on the width because of background similarity. The row total of an item sums its similarity to every other item. In high-dimensional spaces, nearly all items lie at similar distances from each other. At a wide width, the many small similarities to unrelated items therefore dominate the row total, and a few copies change the weight little (Section~\ref{sec:res-copies}).

Cosine used directly is the extreme case, with nearly the same row total for every item. A width at the scale of near-copies removes this background, so that the copies of an item dominate its row total and share its vote.

\paragraph{Kinds and records} The width also decides what counts as one case. At a wide width, similarity weighting gives one vote per kind of record, that is, per dense region of the input space. Near-identical records form one kind even at narrow widths, as the floods of KDD Cup 99 show (Section~\ref{sec:res-clean}). Whether such records should count once or many times is a choice for the evaluator, and the width makes this choice explicit.

\paragraph{Rare combinations of common features} The failure under spurious correlation has a simple~cause. 

A waterbird on land is close to other waterbirds in one respect and to land scenes in another. Its neighborhood is therefore dense, and its weight stays ordinary. Density weighting finds rare regions of the input space. 

Minority groups defined by a combination of common features occupy no such region, so the weighting cannot single them out.

\subsection{When to Report \swf}

\swf{} suits the following situations:

\begin{itemize}
  \item \swf{} is reported next to F1 when a test set may contain repeated items, may overlap with the training data, or may have been padded or assembled from overlapping sources. The recommended widths are $\sigma=0.02\times$ the median distance for tabular features and $0.2\times$ for embeddings, and $N_{\mathrm{eff}}$ is reported with the score.
  \item A large gap between \swf{} and F1 signals a test set whose repeated items favor some models or inflate every score, for instance through overlap with the training data.
  \item When the test set is a faithful sample of the cases met in use, repeated items reflect how often those cases occur, and F1 remains the estimate of performance in use. \swf{} counts each distinct case once and suits the comparison of methods.
  \item Where group labels are available, they are used directly, since group-averaged accuracy is the special case with the group kernel.
  \item Hardness weighting from the inputs alone is not recommended. Changes in the class mix, the label rule or spurious correlations call for other tools.
\end{itemize}

\subsection{Cost}
The weights need all pairwise similarities in the test set. This costs $O(n^2d)$ time for $n$ items with $d$ features, and computing the similarities in blocks keeps the memory linear in $n$. For the 10{,}885 rows of jm1, the exact weights took 0.7~s on a laptop CPU. At the copy width, only near neighbors contribute to the row totals. 

A radius search that ignores pairs more than five widths apart gave the same weights to within $2\times10^{-4}$ in 0.3~s (exploratory). This shortcut extends the score to larger test sets.

\subsection{Limitations}

The idea of SW-F1 presents several limitations as we mention below.
\begin{itemize}
  \item The tabular copies were made with a jitter that matches the copy width. The image copies, made by real augmentations, are therefore the fairer test. The tabular copy width itself was chosen on synthetic data.
  \item On the natural test sets examined, redundancy changed the level of the score more than the ranking of models. The level effect was first found in an exploratory analysis of kc1 and blood. It held on kc1, was absent on blood, and was then replicated on four tabular sets chosen by their share of duplicates.
  \item Hardness was estimated from the inputs with one kernel family. Estimates from model responses or item response theory were not tested as weights.
  \item No direct comparison with threshold-based near-duplicate filters was run.
  \item Most tasks are binary, with CIFAR-10 and three small sets as the multi-class cases. The tabular pools hold classical models, and no text data were used.
\end{itemize}

\section{Conclusion}
Similarity Weighted F1 gives an item and its near-copies one shared vote. It contains accuracy, balanced accuracy and group-averaged accuracy as special cases, and it reports the effective number of independent cases behind a score. In experiments on synthetic, tabular and image data, with settings fixed in advance, it largely neutralized copies added to a test set, provided that the width matched the scale of near-copies. 

On test sets that overlap their training data, it removed 14--78\% of the distance between accuracy and accuracy on new cases on five of six sets. On test sets of distinct items, it left comparisons in place.

Two extensions were less successful. Credit for hard items reduces to an importance weight, and a kernel-based importance passed on the data used to design it and failed on independent data. Under shift, the score adds modest information for tabular covariate shift only. \swf{} is therefore best used next to F1, as a guard against redundant, overlapping and padded test sets.

Natural next steps are text data, where the soft cosine measure supplies the similarity \cite{sidorov2014soft} or a large language model judges it, hardness estimated from model responses \cite{lalor2016irt,rodriguez2021evaluation} as an importance weight, and a comparison with threshold-based near-duplicate filters.

\section*{Acknowledgments}
This work was partially supported by grants 20260626 (G.S.) and 20260367 (I.B.) from the Secretaría de Investigación y Posgrado (SIP) of the Instituto Polit\'ecnico Nacional, Mexico. 

F. Balouchzahi acknowledges support from the Secretar\'{\i}a de Ciencia, Humanidades, Tecnolog\'{\i}a e Innovaci\'on (SECIHTI), Mexico, through the Postdoctoral Fellowship Program (EPM 2025). 

\section*{Data Availability}
All data sets used are public and cited in the text. The research log with every protocol, the analysis code, the notebooks that produce the image predictions and embeddings, the per-seed results and the model-level scores are available  here\footnote{\url{https://github.com/fazlfrs/similarity-weighted-f1}}.

We also make available the Web page, where you can review several values of F1 and SW-F1 or play with them; the link is located on the Web page of Grigori Sidorov\footnote{\url{https://cic.ipn.mx/~sidorov}}.

\section*{Declaration on the Use of Generative AI}
During the preparation of this work, the authors used Claude (Anthropic) in order to edit and revise prose under the authors' direction, check grammar and clarity, organize the structure of sections, and format tables in \LaTeX. 

The research question, experimental design, and interpretation of results are the authors' own contributions. 

After using this tool, the authors reviewed and edited the content as needed and take full responsibility for the content of the published article.

\bibliographystyle{unsrtnat}
\bibliography{references}

\end{document}